%% file: main.tex
\pdfoutput=1
\documentclass[11pt]{article}

\usepackage[preprint]{acl}
\usepackage[T1]{fontenc}
\usepackage[utf8]{inputenc}
\usepackage{times}
\usepackage{latexsym}
\usepackage{microtype}
\usepackage{inconsolata}
\usepackage{amsmath,amssymb,amsthm}
\usepackage{booktabs}
\usepackage{graphicx}
\usepackage{xcolor}
\usepackage{placeins}

\graphicspath{{figures/}}
\input{generated/paper_macros.tex}

\newtheorem{proposition}{Proposition}
\title{Pair, Freeze, Correct:\\
Auditing Model Updates with Few Reference Labels}
\author{Zhengtao Gui$^{1,*}$ \quad Jingyi Guo$^{2,*}$ \quad Weining Shen$^1$ \\[3pt] {\normalfont\large $^1$University of California, Irvine \qquad $^2$The Pennsylvania State University}}
\hypersetup{pdfauthor={Zhengtao Gui, Jingyi Guo, Weining Shen},pdftitle={Pair, Freeze, Correct: Auditing Model Updates with Few Reference Labels}}

\begin{document}
\maketitle
\begingroup
\renewcommand{\thefootnote}{\fnsymbol{footnote}}
\footnotetext[1]{Equal contribution.}
\endgroup

\begin{abstract}
Evaluating a model update means estimating the performance change between the
old and new versions.  Reference labels are costly, so a small sample receives
them while a cheap proxy scores all responses.  Applying single-system methods
separately to each version and subtracting the estimates splits the budget
and ignores that both versions answer the
same prompts.  Paired estimators exploit this dependence but leave open which
pairs to label.  We propose \emph{pair--freeze--correct}: it stratifies
response pairs from the two versions by proxy verdict change, then corrects
the full-population proxy change with reference labels of randomly
sampled pairs.  Following StratPPI, we allocate labels across strata using an
LLM judge's confidence to estimate stratum variability.  Building on this, we
also use reference labels from a historical audit on independent prompts to
improve precision. A \emph{risk-capped} weight bounds the increase in the
continuous allocation objective even when historical error patterns shift.  At equal budgets on mathematics and human-judged QA, pairing
lowers median RMSE by \PtwoPairingReduction{} and
\PtwoQaPairing{} against separately sampled audits, and
confidence allocation over strata and the historical audit reduce RMSE
further.  A prospective experiment on new mathematics prompts confirms
its effectiveness.
\end{abstract}

\section{Introduction}

\begin{figure*}[t]
  \centering
  \includegraphics[width=\textwidth]{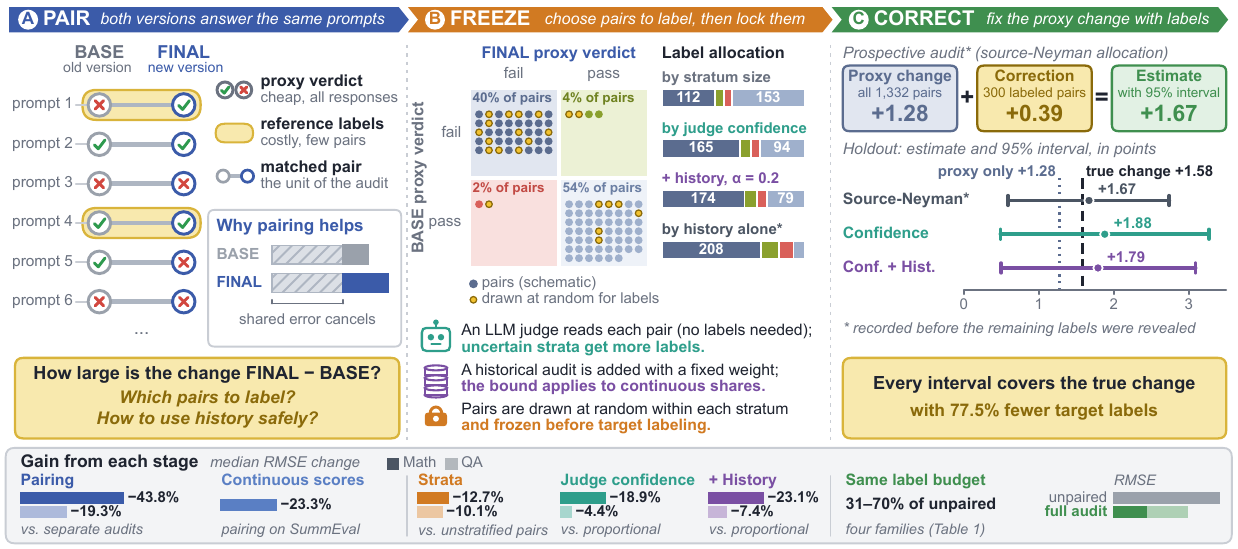}
  \caption{The pair--freeze--correct audit, with the prospective holdout as
  the running example.
  \textbf{A}: BASE and FINAL answer the same prompts, and a few matched pairs
  receive reference labels.
  \textbf{B}: the bars show how the 300 labeled pairs are divided among the
  four strata under each allocation rule. Dots illustrate the allocation with history.
  \textbf{C}: the intervals are the holdout audits under three allocation
  rules; only the source-Neyman audit was prospective
  (Section~\ref{sec:holdout-results}).  Bottom: median RMSE changes relative to the indicated baselines, and the RMSE of the full audit relative to the unpaired baseline
  (Table~\ref{tab:rmse}).}
  \label{fig:overview}
\end{figure*}

Model development is iterative: a new checkpoint, training procedure, or
dataset matters only if it changes performance relative to the previous
version.  Evaluating an update therefore means estimating the performance
change between the old version (BASE) and the new one (FINAL).
Reference labels, such as those from expert review or execution-based
verification, are limited by time and cost
\citep{yin2026decentralized,boyeau2025autoeval,feng2026base,huang2024active}.  Automatic judges can score
every response, but they can be unstable or sensitive to position, score
range, and reasoning presentation
\citep{xu2026j4r,fujinuma2026contrastive,tu2026reasoning}.  As a result, the
evaluator has cheap \emph{proxy} scores for the full response bank but only a
small budget of \emph{reference} labels (Figure~\ref{fig:overview}A), and
needs to decide which responses to label and how to combine the two kinds of
scores.

Prediction-powered inference (PPI) combines inexpensive proxy scores with
limited reference labels for reliable evaluation
\citep{angelopoulos2023ppi,angelopoulos2024ppiplus}.  StratPPI further
improves efficiency through stratification and confidence-guided label
allocation \citep{fisch2024stratppi}.  For model updates, one straightforward
approach is to estimate BASE and FINAL separately and take their difference,
which we call an \emph{endpoint audit}.  Yet independently auditing the two
versions overlooks the dependence between responses to the same prompt,
potentially wasting reference labels.  Paired estimators exploit this
dependence to estimate performance changes more efficiently
\citep{zhou2025cve,gao2026ppe}.  A paired estimator alone, however, does not
determine which pairs should receive reference labels.  Under a limited
budget, labels are best spent on the groups of pairs where the proxy errors
vary most, but these groups are unknown before reference labels are
collected.  Historical audits may help, since iterative development has often
left reference labels on other prompts, but their error patterns may not
transfer to the current evaluation, and an allocation that follows them can
then be less efficient.  Two questions therefore remain open: which pairs to
label, and how to use history safely.

To address these issues, we propose a \emph{pair--freeze--correct} audit
(Figure~\ref{fig:overview}), in which the matched BASE--FINAL pair is the unit
of both sampling and estimation, so the variation shared by the two responses
cancels in their difference.  The audit stratifies pairs by how the proxy
verdict changes between the two versions, allocates labels across strata,
draws pairs at random within each stratum, and freezes the sample before
target references are observed.  It then corrects the full-bank proxy change
with the sampled reference residuals.  To guide label allocation before any
reference label exists, we extend the idea of StratPPI to pairs: the
probabilities that an LLM judge assigns to the joint BASE--FINAL verdict
estimate how much the proxy errors vary in each stratum.  When a historical
audit is available, its reference labels provide a second estimate of stratum
variability.  We mix the historical allocation with a base allocation using a
weight that the auditor sets before target labeling. We prove that this weight bounds the
increase in the continuous allocation objective relative to the base, even when variance
patterns shift.  With pairs sampled randomly within strata and the selection
frozen before target labeling, the residual correction yields a
design-unbiased estimate, regardless of proxy accuracy.

We measure the gain of each design step at equal label budgets in two
studies with binary scores: responses of a mathematics model trained with
reinforcement learning with verifiable rewards (RLVR)
\citep{lambert2024tulu3},
together with a prospective holdout, and human-judged open-domain QA
\citep{wang2023evouna}.  We also evaluate paired auditing with continuous scores, on
human-rated summarization from SummEval \citep{fabbri2021summeval}.  We summarize our
contributions as follows:
\begin{enumerate}
  \item \textbf{Paired change audit with confidence allocation.} Under a
  limited reference budget, we pair the two versions' responses and stratify the pairs by how the proxy verdict changes, obtaining a design-unbiased estimate of the
  change from a few reference labels.  We extend StratPPI's confidence-guided heuristic allocation to joint
  BASE--FINAL verdict probabilities, without historical labels.
  \item \textbf{Risk-capped historical allocation.} We introduce reference
  labels from a historical audit as a second estimate of stratum
  variability, which improves precision further.  The strata that were noisy
  in the source may not be the noisy ones in the target; we control this
  risk with a fixed mixing weight and prove that, for any target, it caps
  the loss and retains part of the gain in the continuous objective.
  \item \textbf{Quantified gains from pairing, strata, and allocation.} We isolate the effects of pairing, transition strata, confidence, and
  historical allocation at equal reference-label budgets, where each step
  lowers median error, and compare sampling designs with alternative
  estimators.  A prospective experiment confirms the effectiveness of the
  method.  On SummEval, pairing improves precision with continuous scores,
  but quartile stratification gives no further gain.
\end{enumerate}

\section{Related Work}

\paragraph{Label-efficient evaluation.}
Label-efficient evaluation estimates the score of a system from a few
reference labels and a proxy that covers every item.  For estimation, PPI corrects the proxy mean with a small labeled sample
\citep{angelopoulos2023ppi,angelopoulos2024ppiplus}, control variates combine
automatic metrics with human judgments \citep{chaganty2018price,dong2026comparative}, and later estimators use synthetic data or regression
\citep{boyeau2025autoeval,eyre2025regression}.  For LLM judges, prior work bounds the achievable label savings, calibrates judge scores \citep{dorner2025limits,lee2025report}, and studies how errors propagate when one judgment is used to infer others \citep{gui2026pruning}.  For sampling, active and adaptive testing choose which items to label
\citep{kossen2021active,zrnic2024active,ashouritaklimi2026ppat,ma2026opal,truong2025reliable},
\citet{gligoric2025unconfident} select items by LLM confidence, and StratPPI \citep{fisch2024stratppi} and \citet{liu2026active} stratify the items and allocate labels across strata.  These methods are designed for the score of one system, although StratPPI also reports a win rate between two systems. \citet{liu2026separating} separate the gains from score-based sampling and estimation in human evaluation. Building on StratPPI, we study paired model-change audits, where the target is the difference between two reference scores and joint judge confidence guides allocation across proxy-transition strata.

\paragraph{Paired model comparison.}
When two models answer the same inputs, paired comparisons exploit the dependence within each pair of responses \citep{mcnemar1947note,miller2024error}.  Paired estimators use it to estimate win rates or performance gaps
\citep{zhou2025cve,gao2026ppe}.  \citet{chatzi2024ranking} rank models from
prediction-powered pairwise comparisons, and \citet{xie2021regression}
measure update regressions by negative flips.  These methods improve how a given labeled sample is used. Active comparison \citep{sawade2012active} chooses the instances to label from the models' predictive distributions, which maximizes test power and minimizes the asymptotic variance of the estimated risk difference.  Our audit instead stratifies pairs by a cheap proxy, allocates labels by judge confidence, and adds a historical audit under a risk cap.

\paragraph{Robust sample allocation.}
A sample allocation is robust if precision degrades little when the
information that guides it is wrong.  Stratified sampling uses Neyman allocation and its robust variants
\citep{cochran1977sampling,wright2016allocation,baik2023robust}, and importance
sampling caps worst-case variance with defensive mixtures
\citep{hesterberg1995weighted,owen2000safe}.  Active inference mixes uncertainty-based and uniform sampling with a tuned weight \citep{zrnic2024active}, and robust sampling chooses the
mixture so that the estimator is never worse than under uniform sampling
\citep{li2025robust}.  Our fixed mixing weight bounds the increase in the continuous objective for every target variance pattern.

\section{Pair--Freeze--Correct Audit}

The audit \emph{pairs} the BASE and FINAL responses to the same input
(Figure~\ref{fig:overview}A), \emph{freezes} a random sample of pairs before
any target reference label is seen (Figure~\ref{fig:overview}B), and
\emph{corrects} the proxy change computed on all pairs with the reference
labels of the sampled pairs (Figure~\ref{fig:overview}C).
Section~\ref{sec:estimator} presents the estimator;
Sections~\ref{sec:confidence} and~\ref{sec:risk-capped} address the two open
questions: which pairs to label, and how to use history safely.

\subsection{Setup and target quantity}
\label{sec:setup}

The \emph{target} is the fixed population of $N$ matched pairs under audit.
For pair $i$, the cheap \emph{proxy} scores $Z_{Bi}$ and $Z_{Fi}$ of the BASE
and FINAL responses are known, and the expensive \emph{reference} scores
$Y_{Bi}$ and $Y_{Fi}$ are hidden at the start.  The \emph{source} is the set
of responses left by a historical audit, together with their scores.  The
main experiments use binary pass/fail scores, but the method applies equally
to continuous scores.

We estimate the average reference change over this fixed population:
\begin{equation}
  \Delta_Y=\frac{1}{N}\sum_{i=1}^N(Y_{Fi}-Y_{Bi}).
\end{equation}
The proxy change $\Delta_Z=N^{-1}\sum_i(Z_{Fi}-Z_{Bi})$ is known, because
every pair has proxy scores, and the audit corrects it.  The coefficient
$\lambda$ is the weight given to the proxy change: $\lambda=1$ takes the
proxy change as it is, and other values convert it to the scale of the
reference when the two scales differ.  For each pair, the paired residual is
the part of the reference change that the scaled proxy change does not
explain:
\begin{equation}
  R_i=(Y_{Fi}-Y_{Bi})-\lambda(Z_{Fi}-Z_{Bi}).
\end{equation}
With binary proxies, the proxy and the reference share the same pass/fail
scale, so we set $\lambda=1$.  Each pair then falls into one of four strata
defined by its two proxy scores, $C_i=(Z_{Bi},Z_{Fi})$: fail$\to$fail,
fail$\to$pass, pass$\to$fail, or pass$\to$pass.  We call them
\emph{transition strata}.  For continuous proxies, $\lambda$ is estimated
from the source and the strata are quantile groups of the proxy change
(Appendix~\ref{sec:robustness-detail}).  The strata depend only on proxy scores, so each pair's
stratum, the stratum sizes $N_c$, and the population shares $W_c=N_c/N$ are
known before any reference score is collected.

\subsection{Paired stratified estimator}
\label{sec:estimator}

The estimate has two parts: the proxy change on all pairs,
$\lambda\Delta_Z$, which is known, and a correction estimated from the
audited pairs.  We draw $m_c$ pairs from each nonempty stratum $c$, uniformly
at random and without replacement, collect reference labels for both
responses of each drawn pair, and average their residuals within the
stratum.  Weighting each stratum by its population share gives the stratified
difference estimator (Figure~\ref{fig:overview}C):
\begin{equation}
  \widehat{\Delta}_Y
  =\lambda\Delta_Z+\sum_c W_c\overline R_{c,A},
\end{equation}
where $A$ is the set of audited pairs and $\overline R_{c,A}$ is the mean
residual of the audited pairs in stratum $c$.

Because the pairs are drawn at random within each stratum, the estimator is
\emph{design-unbiased} for the fixed response population: averaged over all
samples that could have been drawn, it equals the true change $\Delta_Y$.
This holds however accurate the proxy is and whatever the distribution of its
errors (Appendix~\ref{sec:unbiased-proof}).  With independent sampling across strata, the exact design variance is
\begin{equation}
  \operatorname{Var}(\widehat{\Delta}_Y)
  =\sum_c W_c^2
  \left(1-\frac{m_c}{N_c}\right)\frac{S_{R,c}^2}{m_c},
\end{equation}
where $S_{R,c}^2$ is the finite-population residual variance with
denominator $N_c-1$. Fully audited strata, including singletons, contribute zero.  Historical data may be used to choose the sample sizes $m_c$,
but the correction itself uses only the residuals of the audited target
pairs.  Confidence intervals use Satterthwaite $t$ critical values
\citep{satterthwaite1946approximate} and a conservative variance estimate,
which we call the \emph{guarded interval}
(Appendix~\ref{sec:robustness-detail}).

\paragraph{When pairing helps.}
\label{sec:pairing-lambda}
Pairing helps because the proxy tends to make the same error on both
responses to an input: if it overrates the BASE response to a prompt, it
often overrates the FINAL response too.  In the difference between the two
responses, this shared error cancels.  To see this, let
$E_{Bi}=Y_{Bi}-\lambda Z_{Bi}$ and $E_{Fi}=Y_{Fi}-\lambda Z_{Fi}$ be the
proxy errors of the BASE and FINAL responses to input $i$.  The paired
residual is their difference, $R_i=E_{Fi}-E_{Bi}$, and its variance is
\begin{equation}
  S_{E_F-E_B}^{2}=S_{E_F}^{2}+S_{E_B}^{2}-2S_{E_F,E_B},
\end{equation}
where $S_{E_F,E_B}$ is the covariance between the two errors across inputs.
For simple random samples of $0<m<N$ responses per version, pairing
reduces variance by $2(1/m-1/N)S_{E_F,E_B}$ relative to independent
samples when the errors are positively correlated.  In the mathematics study, their
correlation is \PtwoResidualCorrMin{}--\PtwoResidualCorrMax{}.

With binary transition strata, the choice of $\lambda$ does not change the
stratified estimate (Appendix~\ref{sec:lambda-detail}), so we focus on the allocation of labels across strata.

\subsection{Confidence allocation}
\label{sec:confidence}

For fixed positive sample sizes, the estimator is unbiased. With
continuous shares and no binding capacity constraints, Neyman allocation
minimizes variance at a fixed budget. Its shares are proportional to the
population shares times the residual standard deviations.  These standard
deviations are unknown before target labeling, but an estimate
$\tau_c\geq0$ with $\sum_c W_c\tau_c>0$ gives the estimated Neyman shares
\begin{equation}
  s_c(\tau)=\frac{W_c\tau_c}{\sum_dW_d\tau_d}.
  \label{eq:shares}
\end{equation}

The first estimate comes from the confidence of an LLM judge
(\emph{judge confidence}) and needs no reference label.  Following the
heuristic of StratPPI \citep{fisch2024stratppi}, a judge reads both
responses and returns probabilities for the four joint outcomes of
$(Y_{Bi},Y_{Fi})$, which imply a distribution of the residual $R_i$, and
$\tau_c^2$ is the variance of this predicted residual within stratum $c$
(Appendix~\ref{sec:confidence-detail}).  \emph{Confidence allocation} uses
the shares $s(\tau)$ of this estimate.  Like every allocation below, it is
fixed before any target label is observed; Appendix~\ref{sec:acquisition-detail}
describes the rounding to integer sample sizes.

Confidence allocation has two requirements.  First, the scores must be discrete verdicts (pass and fail in our experiments), so that the judge can give a probability for each verdict. Second, a judge must be
able to read both responses of every pair.  Its
gain also depends on how well the judge's uncertainty tracks the true
variability of the strata.  When these requirements are not met,
\emph{proportional} allocation, $p_c=W_c$, takes its place: it gives each stratum labels in proportion to its size. We use it in the experiments with
continuous scores, and as the baseline against which the other allocations
are compared.

\subsection{Risk-capped historical allocation}
\label{sec:risk-capped}

A historical audit, which we call the \emph{source audit}, gives a second
estimate of stratum variability.  Its pairs already have reference labels,
so we compute the residual standard deviation of each of its strata,
$\widetilde\sigma_c$, shrunk toward the pooled source value.  Using
$\widetilde\sigma_c$ in Equation~\ref{eq:shares} gives \emph{source-Neyman}
allocation, $s(\widetilde\sigma)$.

However, the strata that were noisy in the source need not be the noisy ones
in the target, and whether the source estimate helps cannot be checked
without target labels (Appendix~\ref{sec:criterion}).  We therefore start
from a base allocation $b$ that uses no history and move only a fixed
fraction $\alpha$ toward the source-Neyman shares $s=s(\widetilde\sigma)$:
\begin{equation}
  q_c(\alpha)=(1-\alpha)b_c+\alpha s_c,
  \qquad 0\leq\alpha\leq1.
  \label{eq:risk-mixture}
\end{equation}
The audit design requires fixing $\alpha$ before sampling target labels.
With confidence allocation as the base, we call the mixture
\emph{confidence + history}.

To bound the loss and the gain of the mixture, let $v_c=S_{R,c}^2$ be the
true target residual variance of stratum $c$, and define
$\Psi(q;v)=\sum_cW_c^2v_c/q_c$.  With $m$ labeled pairs split as
$m_c=mq_c$, the exact variance equals $\Psi(q;v)/m-\sum_cW_c^2v_c/N_c$.  The
second term does not depend on the allocation, so a smaller $\Psi$ means a
more precise estimate.

\begin{proposition}[risk--gain guarantee]
\label{prop:risk-gain}
For any nonnegative target variance vector $v$, strictly positive
share vectors $b$ and $s$, and $0\leq\alpha<1$,
\begin{align}
 \Psi(q(\alpha);v)&\leq \frac{\Psi(b;v)}{1-\alpha},
 \label{eq:risk-bound}\\
 \Psi(q(\alpha);v)&\leq
 (1-\alpha)\Psi(b;v)+\alpha\Psi(s;v).
 \label{eq:gain-bound}
\end{align}
\end{proposition}

The first inequality limits the loss: whatever the target variances are,
$\Psi$ under the mixture is at most $1/(1-\alpha)$ times $\Psi$ under the
base.  The second keeps part of the benefit: if the source guide lowers
$\Psi$, the mixture keeps at least a fraction $\alpha$ of the reduction.
With $\alpha=\PtwoRiskAlpha$, $\Psi$ increases by at most
\PtwoRiskContinuousBound{}, and at least a fraction \PtwoRiskAlpha{} of any
gain is kept. These percentages apply to $\Psi$ for continuous shares.
They do not directly bound finite-population RMSE after rounding.
Both bounds are relative to the base: with the confidence
base, they limit the loss from a wrong source estimate, not from a wrong
confidence estimate.  The first bound follows defensive mixtures in
importance sampling \citep{hesterberg1995weighted,owen2000safe}.  Proofs are
in Appendix~\ref{sec:risk-proof}; for the integer sample sizes used in the
experiments, we compute the exact finite-population variance directly.

\section{Experimental Setup}

\subsection{Evaluation data and scoring}

We run two main studies, both with binary scores (Table~\ref{tab:design} in Appendix~\ref{sec:reproducibility}).  The first study evaluates an update of a
mathematics model.  Qwen2.5-Math-1.5B-Instruct \citep{yang2024qwen25math} is
trained by reinforcement learning with verifiable rewards (RLVR) under three
independent training seeds.  BASE is the model before training (step 0), and
FINAL is the model after 800 steps.  Each version answers 250 Prealgebra
questions from a fixed test partition of MATH \citep{hendrycks2021math}, four
times per question.  Matching the responses by question and generation seed
gives $250\times4=1{,}000$ BASE--FINAL pairs per training seed.  The
reference label of a response comes from Math-Verify
\citep{kydlicek2026mathverify}.  Two proxies score the same responses, which
gives two families: a strict scorer that compares surface forms, and a Qwen
mathematics scorer (Appendix~\ref{sec:reproducibility}).  The
source consists of two earlier training runs on 200 other questions.

The second study uses human-judged open-domain QA from EVOUNA
\citep{wang2023evouna}, which contains answers to Natural Questions (NQ)
\citep{kwiatkowski2019natural} and TriviaQA \citep{joshi2017triviaqa}.  BASE is GPT-3.5, and FINAL is one of three later systems.  The
reference label is the human judgment of correctness, and the proxy is
lexical match with the gold answers.  Each dataset serves as the source for
the other (Appendix~\ref{sec:qa-replay}).

Each of the four families has three configurations: the three training seeds
in mathematics, and the three FINAL systems in QA.  For confidence
allocation, the judge is Qwen2.5-7B-Instruct \citep{yang2024qwen25}.  It reads the reference
solution or the gold answers together with both responses of a pair, and it
sees no reference label (Appendix~\ref{sec:reproducibility}).

\begin{figure*}[t]
  \centering
  \includegraphics[width=\textwidth]{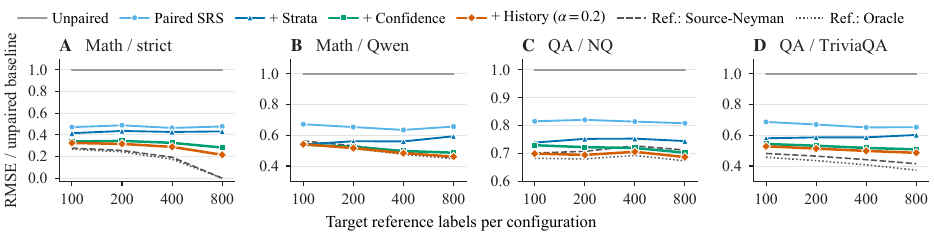}
  \caption{RMSE of each step relative to the stratified unpaired baseline, at
  each budget of target reference labels (lower is better).  Each step adds
  one component to the previous step: paired SRS, transition strata with
  proportional allocation, confidence allocation, and the historical audit
  with $\alpha=\PtwoRiskAlpha$.  The dashed and dotted lines are references: source-Neyman and the oracle
  replace confidence allocation in the stratified paired design, and the
  oracle uses the true target variances and cannot be used in practice.  Each point is the median over the three
  configurations of a family.  The baseline RMSE comes from 1,000 replays, and
  the RMSE of the paired designs is exact.  With the strict proxy at 800
  labels, source-Neyman and the oracle label every pair in the strata that
  have residual variance, so their RMSE is zero.  The vertical ranges of the panels differ.}
  \label{fig:rmse}
\end{figure*}

\subsection{Comparisons, budgets, and metrics}
\label{sec:comparisons}

We first compare paired and unpaired sampling.  An unpaired baseline samples each version separately within its
own proxy-score strata, and paired simple random sampling (paired SRS) draws
matched pairs uniformly from all pairs.  The second comparison adds the four
transition strata with proportional allocation (paired proportional), which
then serves as the baseline for the allocation comparisons.  The third
replaces proportional allocation with confidence allocation.  The fourth adds
a historical audit, either alone (source-Neyman) or mixed with confidence
allocation (confidence + history).  As a reference point, an oracle
allocation uses the true target residual variances; it cannot be used in
practice.

All designs are compared at the same number of target reference labels.  The
pair budgets are $B\in\{50,100,200,400\}$ per configuration.  A paired design
labels both responses of $B$ pairs, which costs $2B$ labels, and an unpaired
design splits the same $2B$ labels between the two versions
(Appendix~\ref{sec:acquisition-detail}).  With six configurations and four
budgets, each study has 24 configuration--budget combinations, which we call
cells.

We measure precision by the root mean squared error (RMSE) of the estimated
change, in percentage points; lower is better.  For the pairing and strata
comparisons, we draw the sample 1,000 times from the same fixed response bank
and compute the RMSE over these draws.  For the allocation comparisons, we
compute the RMSE exactly from the variance formula of
Section~\ref{sec:estimator}.  In both cases, the RMSE is computed for each configuration.  The estimator comparison (Section~\ref{sec:estimator-results}) and the holdout average the estimates of the three training seeds.  We also report coverage, the
fraction of approximate 95\% intervals that contain the true change.  For the
mixing weight, we report $\alpha=\PtwoRiskAlpha$ as an illustrative value.
In this retrospective analysis, we chose both the grid and the illustrative
weight after inspecting the results. Appendix~\ref{sec:risk-proof} gives the full grid.

\begin{table}[t]
  \centering\small
  \setlength{\tabcolsep}{2.6pt}
  \resizebox{\columnwidth}{!}{\input{generated/table_rmse_steps.tex}}
  \caption{RMSE of the estimated change (percentage points; lower is better)
  at 100 pairs per configuration, as the median over the three configurations
  of a family.  From Paired SRS to +Hist.\ ($\alpha=\PtwoRiskAlpha$), each
  column adds one component; source-Neyman and the oracle are references that
  replace confidence allocation.  The unpaired RMSE comes from 1,000 replays, and the other values are exact.  Table~\ref{tab:gains} gives the reductions
  over all budgets.}
  \label{tab:rmse}
\end{table}

\subsection{Prospective holdout and extensions}

The data of the two main studies were available while we developed the
method.  We therefore also test the audit prospectively on 111 new
mathematics prompts, which overlap with neither the retrospective nor the
development data.  With four BASE--FINAL pairs per prompt and three training
seeds, the holdout has 1,332 pairs.  The test follows the order of a real
audit.  We score all responses with the strict proxy.  The source-Neyman
rule, fixed in advance, then selects 100 pairs per training seed, and
Math-Verify scores only the 600 responses in these pairs.  We record the
estimate and its interval before revealing the remaining reference scores.
We also run the same audit with confidence allocation, with every setting
fixed from the mathematics study (Section~\ref{sec:holdout-results}).

Three extensions test the audit in other settings
(Appendix~\ref{sec:robustness-detail}): sampling all pairs of a prompt
together, 14 sensitivity settings, and eight pairs of summarization systems
from SummEval.  SummEval has continuous scores, so it uses proportional
allocation instead of confidence allocation (Section~\ref{sec:confidence}).  Finally,
Appendix~\ref{sec:history-boundary} examines how the gains change when the
proxy is less accurate.

\section{Results}

\subsection{Pairing and strata lower error}
\label{sec:pairing-results}

Table~\ref{tab:rmse} reports the RMSE of each design at 100 pairs per
configuration, and Figure~\ref{fig:rmse} shows the RMSE after each step at
each budget, relative to the unpaired baseline.  Relative to the stratified unpaired baseline, paired SRS lowers RMSE
in all 24 mathematics cells, with a median reduction of
\PtwoPairingReduction{}.  In QA, the median reduction is \PtwoQaPairing{},
again in every cell.  Adding the transition strata with proportional
allocation lowers RMSE further.  Relative to paired SRS, the median reduction
is \PtwoTransitionReduction{} in mathematics and \PtwoQaStrata{} in QA, also
in every cell.

\subsection{Confidence improves allocation}
\label{sec:allocation-results}

Confidence allocation, which needs no reference label to allocate, lowers RMSE.  Relative to
paired proportional sampling, it lowers exact RMSE by a median
\PtwoLadderConfReduction{} in mathematics, where it improves
\PtwoLadderConfImproved{} of the 24 cells, and by \PtwoQaConfReduction{} in
QA, where it improves all \PtwoQaCells{} cells.  Together with the transition
strata, it lowers RMSE by \PtwoStrataConfMath{} in mathematics and
\PtwoStrataConfQa{} in QA relative to unstratified paired sampling.

Confidence allocation works even though the judge is often wrong.  For each
pair, the judge predicts whether the BASE response and the FINAL response are
correct, and both predictions are right for only \PtwoCritJudgeMath{} of
pairs in mathematics and \PtwoQaJudgeMin{}--\PtwoQaJudgeMax{} in QA.  The
allocation does not use these predictions as labels.  It uses only how
uncertain the judge is in each stratum, which estimates how much the proxy
errors vary there and therefore where more labels are needed.  The judge
itself would be a poor replacement for the proxy: when its predictions are
used as the proxy, RMSE under proportional allocation is higher in all
\PtwoJudgeCells{} cells of the two studies (median ratio
\PtwoJudgeProxyRatio{}; Appendix~\ref{sec:history-boundary}).

\subsection{History helps further at capped risk}
\label{sec:history-results}

A historical audit improves the allocation further.  Source-Neyman follows
the historical audit entirely.  Relative to paired proportional sampling, it
lowers RMSE by a median \PtwoLadderSourceReduction{} in mathematics and
\PtwoQaSourceReduction{} in QA, close to the \PtwoLadderOracleReduction{} and
\PtwoQaOracleReduction{} of the oracle.  Its guarded 95\% intervals cover the
true change in \PtwoMeanCoverage{} of mathematics replays on average (minimum
\PtwoMinCoverage{}) and in \PtwoQaCoverageMean{} of QA replays (minimum
\PtwoQaCoverageMin{}).  With the weight capped at $\alpha=\PtwoRiskAlpha$,
the historical audit still improves precision.  Confidence + history lowers
RMSE by a further median \PtwoLadderMixOverConf{} over confidence allocation
in mathematics, improving 22 of 24 cells. Relative to paired proportional sampling, it lowers RMSE by
\PtwoLadderMixReduction{} in mathematics and \PtwoQaMixReduction{} in QA;
relative to unstratified paired sampling, by \PtwoStrataMixMath{} and
\PtwoStrataMixQa{}.  These budgets do not count the labels of the historical
audit.  When these labels are charged, the number of target audits needed
to offset their cost depends on the proxy, historical sample size, and pilot
draws (Appendix~\ref{sec:source-costs}).

Following the historical audit entirely is risky, which is why its weight is
capped.  We test the cap with the proportional base, on all ten system pairs of each QA dataset, with the other dataset as the historical audit.  There, source-Neyman is worse than
proportional allocation in \PtwoQaAllPairsSourceWorse{} of
\PtwoQaAllPairsCells{} cells, whereas the mixture of proportional and
historical allocation (\emph{proportional + history}) with
$\alpha=\PtwoRiskAlpha$ improves all of them (Appendix~\ref{sec:qa-replay}).
In mathematics, this mixture lowers RMSE by \PtwoRiskNaturalReduction{} and
improves \PtwoRiskNaturalImproved{} cells.  In four synthetic stress tests of
the source--target variance pattern, its RMSE is at most
\PtwoRiskStressWorst{} that of proportional sampling, whereas the RMSE of
source-Neyman reaches \PtwoRiskPureStressWorst{}
(Table~\ref{tab:risk-capped}).

\subsection{Selection outweighs estimator choice}
\label{sec:estimator-results}

We also compare changing how the estimate is computed with changing which
pairs are labeled, in the mathematics study
(Table~\ref{tab:icml-baselines}, Appendix~\ref{sec:icml-baselines}).  Among
the estimators applied to the same samples, the control-variate estimator
(CVE) of \citet{zhou2025cve} and PPI++ \citep{angelopoulos2024ppiplus} give
identical estimates here and achieve the lowest RMSE.  Changing the selection lowers
RMSE further.  Relative to CVE, source-Neyman lowers family-pooled RMSE by
\PtwoFiniteSourceGainFifty{}, \PtwoFiniteSourceGainOneHundred{},
\PtwoFiniteSourceGainTwoHundred{}, and \PtwoFiniteSourceGainFourHundred{} at
50, 100, 200, and 400 pairs per seed.  Confidence allocation, which uses no
labels from the historical audit, also has lower RMSE than every estimator
on the shared samples.

\begin{table}[t]
  \centering\small
  \input{generated/table_icml_baselines_ladder.tex}
  \caption{RMSE of the estimated change in the mathematics study, in
  percentage points, by the number of labeled pairs per training seed $B$.
  The estimate of a family averages its three training seeds, and each entry is the root mean square of the RMSEs of the two families (strict and Qwen proxy), from the original 1,000 replays.  In each replay, the estimators in the first
  block share one paired SRS sample, and each design in the second block
  draws its own sample under the same budget.}
  \label{tab:icml-baselines}
\end{table}

\subsection{A holdout confirms the audit}
\label{sec:holdout-results}

On the prospective mathematics holdout, Math-Verify scores the 300 selected
pairs (600 responses), \PtwoProsLabelReduction{} fewer labels than scoring
all 2,664 responses.  The estimated pass-rate change is \PtwoProsEstimate{}
percentage points, with an approximate 95\% guarded interval of
[\PtwoProsLower{}, \PtwoProsUpper{}].  Both were recorded before the
remaining reference scores were revealed
(Appendix~\ref{sec:prospective-seeds}).  The true change is \PtwoProsTruth{}
points, so the recorded interval covers it.  We also run the same audit with
confidence allocation in place of source-Neyman; Figure~\ref{fig:overview}B
shows how each rule divides the labeled pairs among the strata.  At the same budget, the estimated change is
\PtwoHoMixEst{} points, with an interval of [\PtwoHoMixLower{},
\PtwoHoMixUpper{}], for confidence + history, and \PtwoHoConfEst{} points,
with [\PtwoHoConfLower{}, \PtwoHoConfUpper{}], for confidence allocation
alone (Figure~\ref{fig:overview}C).  At 200 pairs per seed, the two estimates are
\PtwoHbTwoHundredMixEst{} points, with [\PtwoHbTwoHundredMixLower{},
\PtwoHbTwoHundredMixUpper{}], and \PtwoHbTwoHundredConfEst{} points, with
[\PtwoHbTwoHundredConfLower{}, \PtwoHbTwoHundredConfUpper{}].  All these
intervals cover the true change, as do those at 50 and 400 pairs
(Table~\ref{tab:holdout-budgets}).  With all reference scores available, we also compare the rules by RMSE at the 100-pair budget: relative to paired proportional sampling, source-Neyman lowers RMSE by \PtwoProsHoldoutReduction{} in 1,000 repeated samples, and by exact RMSE confidence allocation lowers it by \PtwoHoConf{} and confidence + history by \PtwoHoMix{}.

\subsection{Pairing carries over to other settings}
\label{sec:transfer-results}

\begin{figure}[t]
  \centering
  \includegraphics[width=\columnwidth]{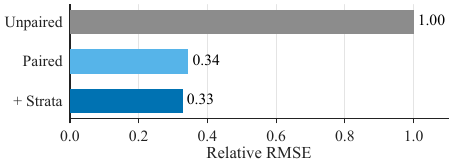}
  \caption{Prompt-cluster sampling in the mathematics study: median RMSE
  relative to the unpaired design.  The bars are ratios of median RMSE,
  whereas the text reports the median of the per-cell reductions, so the two
  need not agree.}
  \label{fig:transfer}
\end{figure}

Pairing also lowers RMSE in the extension settings.  When all four pairs of a
sampled prompt are audited together (Appendix~\ref{sec:robustness-detail},
Figure~\ref{fig:transfer}), pairing lowers median RMSE by
\PtwoClusterPairing{}, and strata on the sign of the prompt-level proxy
change lower it by a further \PtwoClusterStratification{}.  With continuous
scores, pairing lowers RMSE by \PtwoHumanPairing{} on SummEval, where the
quartile strata of the proxy change give no further gain.  In the mathematics
study, the gains from pairing and strata persist across 14 sensitivity
settings (Appendix~\ref{sec:robustness-detail}).

\section{Discussion and Conclusion}

We studied how to estimate the performance change of a model update from
few reference labels: which pairs to label, and how to use history safely.
The paired change audit takes the matched BASE--FINAL pair as the unit, so
the variation shared by the two versions cancels, and it allocates labels by
judge confidence before any reference label exists.  Both steps lower the error of the estimated change, even though the judge is often wrong.
A fixed mixing weight limits the loss in the continuous allocation
objective when historical error patterns shift and retains part of any gain.  A prospective experiment confirms the audit, and pairing
remains effective with continuous scores.

This work improves the precision of the estimated change under a fixed
budget of reference labels, so that evaluators with a small budget can judge the effect of an update with less error.  The audit applies
whenever two versions answer the same prompts and a cheap proxy scores every
response, as in iterative development.  An evaluator can start with paired
proportional sampling, let judge confidence guide the allocation, and add a
historical audit under the cap when one is available.

\section*{Limitations}

Our study focuses on performance changes within fixed finite response banks,
with experiments on mathematics, open-domain QA, and summarization.  Further evaluation is needed across a broader range of
models, domains, and settings.  Inference about unseen prompts \citep{miller2024error} and variation
across training seeds also requires further study.  The wording of each prompt
is also fixed, although rewording alone can change correctness
\citep{sclar2024quantifying,mizrahi2024state,gui2026robustness}.

Evaluation results depend on the reference scoring criteria; automatic
evaluators and human ratings may capture different dimensions of quality
\citep{fabbri2021summeval,wang2023evouna}.
The additional gains from source-guided allocation depend on how well
historical information matches the current data and do not improve precision
on every task.  The protocol frozen for the prospective holdout specified
source-Neyman; the audits with confidence allocation follow the same
procedure but were not part of that frozen protocol.

We measure budgets by the number of reference labels and have not fully
assessed the costs and latency of different scoring approaches.  Future work
can examine successive model updates, interval calibration for sparse
residuals, historical allocation under distribution shift, and practical
evaluation workflows to assess long-term performance and end-to-end costs.

\begingroup
\emergencystretch=1em
\bibliography{references}
\endgroup

\appendix
\raggedbottom

\section{Statistical Properties}

\subsection{Design unbiasedness}
\label{sec:unbiased-proof}

The target population, the coefficient $\lambda$, and the stratum sample
sizes $m_c$ are fixed before sampling.  Under simple random sampling without
replacement within each stratum, the sample mean of the residuals is unbiased
for the stratum mean, $E(\overline R_{c,A})=\overline R_c$.  Therefore
\[
E(\widehat\Delta_Y)
=\lambda\Delta_Z+\sum_cW_c\overline R_c
=\Delta_Y.
\]
Because the strata are sampled independently, the variance of the estimator
is the expression in Section~\ref{sec:estimator}
\citep{cochran1977sampling}.  The sample sizes $m_c$ and the coefficient
$\lambda$ may be chosen from a historical audit, as long as they are fixed
before the target sample is drawn.

\subsection{Risk-capped allocation}

\label{sec:risk-proof}

\paragraph{Proof of Proposition~\ref{prop:risk-gain}.}
We first prove the risk bound.  Every stratum receives at least a fraction
$1-\alpha$ of its base share, $q_c(\alpha)\geq(1-\alpha)b_c$, so
\[
 \Psi(q(\alpha);v)
 \leq \sum_c\frac{W_c^2v_c}{(1-\alpha)b_c}
 =\frac{\Psi(b;v)}{1-\alpha}.
\]
We next prove the gain bound.  The function $x\mapsto 1/x$ is convex on
$(0,\infty)$, hence
\[
 \frac{1}{(1-\alpha)b_c+\alpha s_c}
 \leq \frac{1-\alpha}{b_c}+\frac{\alpha}{s_c}.
\]
Multiplying by $W_c^2v_c$ and summing over the strata gives
Equation~\ref{eq:gain-bound}, which is equivalent to
\[
 \Psi(b;v)-\Psi(q(\alpha);v)
 \geq \alpha\{\Psi(b;v)-\Psi(s;v)\}.
\]

\begin{table}[t]
  \centering\small
  \input{generated/table_risk_capped_ladder.tex}
  \caption{RMSE of the mixture $q(\alpha)$ divided by the RMSE of its base
  allocation, after rounding to integer sample sizes (lower is better).
  Median ratio: median over the 24 mathematics cells, with proportional or
  confidence allocation as the base.  Stress: largest ratio over four
  synthetic populations at three budgets, with proportional allocation as the
  base.  $\alpha=1$ is pure source-Neyman.}
  \label{tab:risk-capped}
\end{table}

Table~\ref{tab:risk-capped} reports these ratios for several values of
$\alpha$, on the 24 mathematics cells and on four synthetic populations at
pair budgets of 50, 100, and 200.  In two of the synthetic populations, the
source and the target have the same error pattern: the errors are
concentrated in the fail$\to$pass and pass$\to$fail strata, or they are
spread evenly over the strata.  In the other two, the pattern changes between
the source and the target: the high-variance strata are swapped, or errors
are added to a stratum that looks reliable in the source.

A larger $\alpha$ keeps more of the gain from the historical audit, but it
also increases the largest loss in the stress tests.  Pure source-Neyman
($\alpha=1$) has the largest median gain and the largest stress loss.

\subsection{When an estimated allocation beats proportional allocation}
\label{sec:criterion}

Equation~\ref{eq:shares} gives each stratum a share proportional to
$W_c\tau_c$, where $\tau_c$ is the estimated standard deviation of the
residuals in stratum $c$. We assume $\tau_c>0$ in each nonempty stratum.  Let
$\operatorname{Cov}_W$ denote the covariance across strata with weights
$W_c$, and let $p$ denote proportional allocation.

\begin{proposition}[allocation criterion]
\label{prop:criterion}
For $q=s(\tau)$ and every target variance vector $v$,
\[
 \Psi(p;v)-\Psi(q;v)=\operatorname{Cov}_W\!\left(\tau,\,v/\tau\right).
\]
\end{proposition}

\paragraph{Proof.}
Substituting $q$ gives
$\Psi(q;v)=\bigl(\sum_cW_c\tau_c\bigr)\bigl(\sum_cW_cv_c/\tau_c\bigr)$,
and $\Psi(p;v)=\sum_cW_cv_c=\sum_cW_c\tau_c(v_c/\tau_c)$.  Their difference
is the weighted mean of the product of $\tau_c$ and $v_c/\tau_c$ minus the
product of their weighted means, which is the covariance.

For continuous shares, the estimated allocation improves on proportional
allocation exactly when this covariance is positive. Individual rank
reversals between $\tau_c$ and $v_c/\tau_c$ are compatible with a positive covariance.
Three cases follow.  (i)~\emph{Aligned estimates.}  If $\tau_c$ is
proportional to the true standard deviation $\sqrt{v_c}$, the covariance
equals the weighted variance of the true standard deviations, which is the
full gain of Neyman allocation.  (ii)~\emph{Nothing to gain.}  If the true
variances are equal and strictly positive, proportional allocation is already
optimal.  The covariance is negative for every non-constant $\tau$, so any
nonproportional allocation loses precision. A constant $\tau$ reproduces
proportional allocation.  (iii)~\emph{Misaligned estimates.}  If $\tau_c\to0$
in one stratum with $v_c>0$ while estimates in all other strata remain
fixed and positive, the loss grows without bound provided there is at least
one other nonempty stratum. The gain can never exceed the Neyman gain.  This asymmetry is the reason for the mixture in
Equation~\ref{eq:risk-mixture}.

\subsection{Confidence estimate for pairs}
\label{sec:confidence-detail}

For pair $i$, the judge returns a probability $\pi_i(y_B,y_F)$ for each of
the four joint outcomes $(Y_{Bi},Y_{Fi})\in\{0,1\}^2$.  These probabilities
give a predicted distribution of the reference change $Y_{Fi}-Y_{Bi}$: it
equals $-1$ with probability $\pi_i(1,0)$, $0$ with probability
$\pi_i(0,0)+\pi_i(1,1)$, and $+1$ with probability $\pi_i(0,1)$.  Subtracting
the proxy change, which is known for every pair, gives the predicted residual
$\widetilde R_i$.  Let $\mu_c$ be the mean of $E_{\pi_i}(\widetilde R_i)$
over the pairs of stratum $c$.  The confidence estimate is
\[
 \tau_c^2=\frac{1}{N_c}\sum_{i\in c}
 E_{\pi_i}\bigl\{(\widetilde R_i-\mu_c)^2\bigr\}.
\]
It uses every pair in the bank and no reference label.  This is the variance
heuristic of StratPPI \citep{fisch2024stratppi} applied to the paired
residual, with the judge's joint verdict on a pair in place of its prediction
for a single response.

\section{Estimator and Sampling Comparisons}

\label{sec:icml-baselines}

This appendix compares two ways of improving precision at a fixed label
budget: changing the estimator applied to a given sample, and changing the
sampling design.  Table~\ref{tab:icml-baselines} reports both for the
mathematics study.  In the first block, all estimators use the same sample,
drawn by paired simple random sampling (paired SRS).  In the second block,
every design uses the stratified difference estimator of
Section~\ref{sec:estimator}, and only the sampling design changes.  In the original 1,000 replays, CVE had lower RMSE than the classical
estimator at every budget, and the three stratified designs had lower RMSE
than both. Confidence allocation uses no historical labels.

At $B=50$, changing the seed schedule reversed the order of CVE and
proportional allocation (1.036 vs.\ 1.043). A check with 200,000 CVE
draws gave 1.089, versus exact RMSEs of 0.991 for proportional allocation
and 0.769 for source-Neyman.

\paragraph{Estimators.}
Let $D_{Y,i}=Y_{Fi}-Y_{Bi}$ and $D_{Z,i}=Z_{Fi}-Z_{Bi}$ be the reference
difference and the proxy difference of pair $i$.  So that all estimators work
on the same bounded scale, we rescale the differences to $[0,1]$:
$h_i=(D_{Y,i}+1)/2$ and $f_i=(D_{Z,i}+1)/2$, which take values in
$\{0,0.5,1\}$.  Let $n$ of the $N$ pairs be labeled.  The classical estimator
is the mean of $h$ over the labeled pairs and uses no proxy.  CVE, the
control-variate estimator of \citet{zhou2025cve}, adds a correction to this
mean: the regression slope of $h$ on $f$,
$\widehat{\operatorname{Cov}}(h,f)/\widehat{\operatorname{Var}}(f)$,
estimated on the labeled pairs, multiplied by the difference between the mean
of $f$ over all $N$ pairs and its mean over the labeled pairs.  We set the slope to zero if the labeled proxy is constant.
Our finite-bank implementation of PPI++ \citep{angelopoulos2024ppiplus}
uses the same slope and full-bank mean, so it shares a row with CVE.
Equivalently, the difference between the unlabeled and labeled proxy
means must be scaled by $(N-n)/N$ for $n<N$.  Each estimate $\widehat\mu_h$ of the mean of $h$ is converted back to
an estimate of the change by $\widehat\Delta_Y=2\widehat\mu_h-1$.

\paragraph{Role of the coefficient $\lambda$.}
\label{sec:lambda-detail}
With binary proxies, all pairs in a transition stratum have the same proxy
difference, $D_{Z,i}=d_c$.  The stratum mean of the residuals is then
$\overline D_{Y,c,A}-\lambda d_c$, where $\overline D_{Y,c,A}$ is the mean
reference difference of the labeled pairs in stratum $c$.  Because
$\Delta_Z=\sum_cW_cd_c$, the estimator of Section~\ref{sec:estimator} reduces
to $\widehat\Delta_Y=\sum_cW_c\overline D_{Y,c,A}$.  The estimate, the
within-stratum residual variances, and the allocations based on them
therefore do not depend on $\lambda$.  Without strata, as in paired SRS, the
coefficient does affect precision, which is why the first block of
Table~\ref{tab:icml-baselines} compares estimators that choose it
differently.

\paragraph{Comparison protocol.}
\label{sec:acquisition-detail}
All designs are compared at the same number of target reference labels.  A
paired design labels both responses of each selected pair.  An unpaired
design spends the same number of labels on responses sampled separately from
the two versions.  The paired designs with transition strata share the
strata, the estimator, and the finite-population correction, and differ only
in the stratum sample sizes $m_c$.  Every allocation is first computed as
continuous shares; for confidence + history and proportional + history, the
shares of the two components are mixed at this stage.  For the binary studies we first assign
$\min(4,N_c)$ pairs per stratum and allocate the remaining pairs according
to the shares among strata with capacity.  The oracle allocation uses the
true residual standard deviations $S_{R,c}$ of the target, which are unknown
in practice.

\section{Extension Experiments}

\label{sec:robustness-detail}

\paragraph{Prompt clusters.}
In the main studies, each response pair is sampled on its own.  An evaluator
may instead label all responses to a prompt together.
Section~\ref{sec:transfer-results} therefore repeats the mathematics study
with cluster sampling, in which the prompt is the sampling unit: a design
samples whole prompts and labels all four pairs of each sampled prompt.  Each
configuration has 250 prompts, and the budgets are 200, 400, and 800 response
labels, that is, 25, 50, and 100 prompts.  The unpaired design samples
prompts separately for the two versions.  The paired designs sample prompts
by simple random sampling or within three strata, defined by whether the mean
proxy change of a prompt is negative, zero, or positive.

\paragraph{Guarded interval.}
With rare errors, a small sample may contain no error in some stratum.  The
sample variance of that stratum is then zero, and the interval is too
narrow.  The guarded interval protects against this in two ways.  It
estimates the residual variance of each stratum by the larger of the
estimate from the target sample and the estimate from the historical audit,
and it multiplies the total estimated variance by 1.21, which widens the
standard error by 10\%.  We use it in the mathematics and QA studies, on
SummEval, and on the prospective holdout.

\paragraph{Sensitivity analysis.}
In the mathematics study, we vary four settings one at a time: the minimum
number of pairs per stratum, the shrinkage strength of the historical
variances, a second smoothing weight for these variances, and the variance
multiplier of the guarded interval.  Together with the default, this gives 14
settings.  The gains from pairing and from the transition strata persist in
every setting.  The lowest coverage of the guarded intervals under
source-Neyman allocation is \PtwoSensitivityMinCoverage{} with the default
multiplier of 1.21 and \PtwoSensitivityAllMinCoverage{} without a
multiplier.

\paragraph{Continuous proxies.}
When the proxy is continuous, the proxy and the reference need not share a
scale, so the coefficient $\lambda$ is no longer set to one.  We estimate it
by least squares on the historical data, so no target reference label is
used.  The strata are quantile groups: the pairs are sorted by their proxy
change (FINAL minus BASE) and cut into groups of equal size at quantiles
fixed in advance.

\paragraph{SummEval.}
SummEval provides expert ratings of system summaries for 100 news articles.
We form eight disjoint pairs of summarization systems; in each pair, one
system takes the role of BASE and the other the role of FINAL.  The reference
score of a summary is the mean of three expert relevance ratings on a 1--5
scale, and the proxy is its mean token-overlap F1 with the released reference
summaries.  For each target pair of systems, the other seven pairs serve as
the historical data.  From them we estimate the residual variances and the
coefficient, as the slope of the reference difference on the proxy
difference.  We label 10, 20, 30, or 50 summary pairs, and the strata are the
quartiles of the proxy change.  Relative to paired SRS, the median RMSE
reduction from these strata is \PtwoHumanStratification{}, that is, RMSE
increases slightly. We require at least two pairs per quartile. Pairing met
the 20\% median reduction target, while stratification missed its 5\% target.
Mean coverage of the nominal 95\% intervals was 98.9\%, above the
90--98\% evaluation range.

\section{Prospective Validation and Allocation Analyses}

\label{sec:natural-detail}

\subsection{Prospective per-seed results}
\label{sec:prospective-seeds}

The change reported in Section~\ref{sec:holdout-results} is the equal-weight
average over the three training seeds.  For the individual seeds, the
estimates are $+4.59$, $-0.62$, and $+1.03$ percentage points, and the true
changes are $+3.60$, $-0.23$, and $+1.35$.  Each guarded 95\% interval,
recorded before the remaining reference scores were revealed, contains the
true change of its seed.

Table~\ref{tab:holdout-budgets} reports the audits of the holdout at the four
budgets of the mathematics study, for three allocation rules.  Each entry
comes from one sample, drawn under the protocol of the prospective audit.
Every interval covers the true change of \PtwoProsTruth{} points, and the
same holds for the interval of each training seed.  At 50 pairs per seed, the
intervals include zero, so these samples do not establish the sign of the change.  At 400 pairs, nearly all 444 pairs of a seed are labeled, and
the three rules give the same result.

\begin{table}[t]
  \centering\small
  \setlength{\tabcolsep}{3pt}
  \resizebox{\columnwidth}{!}{\input{generated/table_holdout_budgets.tex}}
  \caption{Audits of the prospective holdout at each budget: estimated
  change and guarded 95\% interval, in percentage points.  Pairs: number of
  labeled pairs per training seed.  Each pair requires two reference labels,
  so 100 pairs per seed use 600 of the 2,664 labels.  The source-Neyman audit
  at 100 pairs is the prospective audit of
  Section~\ref{sec:holdout-results}.}
  \label{tab:holdout-budgets}
\end{table}

\subsection{Historical allocation and total label costs}
\label{sec:source-costs}
The budgets in the main text count only target labels.  This section also
counts the labels of the historical audit.  These labels are paid once, and
the historical audit is then reused in several successive target audits,
each with 100 pairs per training seed.  We compare source-Neyman allocation
with proportional sampling that spends at least the same total number of
labels on the target audits alone.  The historical audit labels 20, 50, 100,
or 200 pairs in each of its two training runs.  We compared median RMSE at 1, 2, 4, 8, and 16 target audits.
In the original 12 pilot draws per setting, source-Neyman first beat
proportional sampling at one audit for all four historical budgets with the
strict proxy. With Qwen, it first did so at two audits for 20 historical pairs
per run and never did so for the larger budgets.

These thresholds are sensitive to sampling. In a follow-up check of three
selected settings, we drew 10,000 new historical pilots per setting and
computed exact target RMSE conditional on each allocation. The first
favorable grid point was two audits for both the strict proxy at 200 pairs
and Qwen at 20 pairs. For Qwen at 50 pairs, it was eight audits, with a
median RMSE ratio of 0.9983 relative to proportional sampling.

\subsection{When estimated allocations help}
\label{sec:history-boundary}

Proposition~\ref{prop:criterion} states when an estimated allocation is
better than proportional allocation: the covariance between the estimates
$\tau_c$ and the ratios $v_c/\tau_c$ must be positive.  In the mathematics
study, this covariance is positive in all \PtwoCritRlvrConfigs{}
configurations, for the estimates from the historical audit and for the
confidence estimates (Appendix~\ref{sec:confidence-detail}), and both
allocations lower median RMSE (Table~\ref{tab:gains}).

\paragraph{The judge as a proxy.}
The judge is more useful for allocation than as a proxy.  Its verdicts on
single responses are less accurate than the cheap proxies:
\PtwoJudgeAccMath{} against \PtwoProxyAccMath{} in mathematics, and
\PtwoJudgeAccQa{} against \PtwoProxyAccQa{} in QA.  To test the judge as a
proxy, we replace the proxy score of each response by the judge's most
probable verdict, so that the transition strata and the residuals are defined
by the judge.  Under proportional allocation, the exact RMSE is then higher
than with the original proxy in all \PtwoJudgeCells{} mathematics and QA
cells; the median ratio of the two RMSEs is \PtwoJudgeProxyRatio{}.

\paragraph{Less accurate proxies.}
We also examine how the audit behaves when the proxy is less accurate.  We
compare the paired proportional audit, which uses the proxy for the strata
and for the correction, with paired SRS that uses no proxy.  Both are
evaluated by exact RMSE, and we report the median reduction over the four
budgets of each configuration.  With the Qwen proxy, which agrees with the
reference on \PtwoPxAccQwen{} of responses, the audit lowers RMSE by
\PtwoPxGainQwen{}.  With the strict proxy (agreement \PtwoPxAccStrict{}) and
with lexical match on TriviaQA (\PtwoPxAccTq{}), it lowers RMSE by
\PtwoPxGainStrict{} and \PtwoPxGainTq{}.  With lexical match on NQ
(\PtwoPxAccNq{}), it lowers RMSE by \PtwoPxGainNq{}.  Across these 12
configurations, the correlation between proxy accuracy and the RMSE reduction
is \PtwoPxCorr{}.  When the judge's verdict replaces the proxy (accuracy
\PtwoPxJudgeAcc{}), the median reduction over the \PtwoJudgeCells{} cells is
\PtwoPxJudgeMedian{} and the largest is \PtwoPxJudgeMax{}, and the audit is
slightly worse than paired SRS without a proxy in \PtwoPxJudgeWorse{} cells.
With the judge as proxy, median RMSE was close to that of paired sampling
without a proxy.  Accuracy alone does not determine the gain.  The judge in mathematics
is about as accurate as lexical match on NQ, yet the reductions are
\PtwoPxJudgeMathGain{} and \PtwoPxGainNq{}.

\section{Human-Judged Open-Domain QA}

\label{sec:qa-replay}

\paragraph{Data.}
EVOUNA \citep{wang2023evouna} collects the answers of five QA systems to
questions from Natural Questions (NQ) and TriviaQA, together with a human
judgment of whether each answer is correct.  We remove the questions that the
dataset marks as improper, which leaves 3,020 questions in NQ and 1,938 in
TriviaQA. The NQ comparison with Bing Chat has 3,016 matched pairs. The human judgment is the reference label.  The proxy is lexical
match, as implemented in the dataset repository: an answer passes if, after
normalization, it contains one of the gold answer strings.  Most errors are false negatives. We observe nonzero residual
variance in every transition stratum of the six main comparisons.

\paragraph{Design.}
BASE is GPT-3.5, the earliest language model in the dataset, and FINAL is
ChatGPT, GPT-4, or Bing Chat.  This gives three comparisons per dataset and
six configurations, in which the true change ranges from \PtwoQaTruthMin{}
to \PtwoQaTruthMax{} percentage points.  These are separately released
systems, not successive checkpoints of one model.  For each dataset, the three comparisons on the other
dataset form the historical audit, so the historical audit and the target
share no question.  The estimator, the budgets, and all settings are those of
the mathematics study, which gives \PtwoQaCells{} cells.  The judge is also
the same model; it reads the question, the gold answers, and the two answers
of a pair.

\paragraph{Results.}
Sections~\ref{sec:pairing-results}--\ref{sec:history-results} and
Tables~\ref{tab:rmse} and~\ref{tab:gains} report the results;
Table~\ref{tab:gains} gives the median RMSE reduction from each step for the
mathematics and QA families.  The covariance in
Proposition~\ref{prop:criterion} is positive in all six QA configurations.
A further comparison uses all ten pairs that can be formed from the five
systems.  Every pair of systems on one dataset is a target, and the same pair
on the other dataset is its historical audit, which gives
\PtwoQaAllPairsCells{} cells.  Source-Neyman is worse than proportional
allocation in \PtwoQaAllPairsSourceWorse{} of them, whereas proportional +
history with $\alpha=\PtwoRiskAlpha$ improves all of them.

\begin{table}[t]
  \centering\small
  \setlength{\tabcolsep}{2.6pt}
  \resizebox{\columnwidth}{!}{\input{generated/table_gains.tex}}
  \caption{Median RMSE reduction from each step over the 12 cells of each
  family (higher is better).  Pairing: paired SRS relative to the stratified
  unpaired baseline.  Strata: paired proportional relative to paired SRS.
  These two columns come from 1,000 replays.  The four allocation columns
  give the reduction in exact RMSE relative to paired proportional sampling.
  Conf.+Hist.: confidence + history with $\alpha=\PtwoRiskAlpha$; Oracle:
  allocation with the true target variances, which cannot be used in
  practice.}
  \label{tab:gains}
\end{table}

\FloatBarrier
\section{Reproducibility Details}

\label{sec:reproducibility}

\paragraph{Response banks and scoring.}
The prospective mathematics holdout uses Qwen2.5-Math-1.5B-Instruct
(revision \texttt{aafeb0fc6f22}).  In each training run, BASE is the
checkpoint at step 0 and FINAL is the checkpoint at step 800.  The questions
come from the Prealgebra subset of the test split of
\texttt{EleutherAI/hendrycks\_math}.  Responses are generated with the chat
template of the model, temperature 0.8, nucleus sampling with $p=0.95$, and a
limit of 512 tokens; top-$k$ truncation is not used.  BASE and FINAL use the
same generation seeds, so the two responses of a pair share a seed.  The
strict proxy passes a response only if its answer matches the reference
answer exactly in surface form.  The Qwen proxy is the answer checker of the
official Qwen2.5-Math evaluation code.  A response from which Math-Verify
cannot extract an answer receives a reference label of zero.  Table~\ref{tab:design} summarizes the two studies.

\begin{table}[htbp]
\centering\small
\setlength{\tabcolsep}{2.6pt}
\resizebox{\columnwidth}{!}{\input{generated/table_design.tex}}
\caption{The two studies.  Each family has three configurations: training
seeds in mathematics and FINAL systems in QA.  Mathematics has four response
pairs per question and QA at most one (3,016 matches for Bing Chat on NQ).  Proxy acc.: response-level agreement
of the proxy with the reference; Human: human judgment.}
\label{tab:design}
\end{table}

\paragraph{Audit settings.}
In the mathematics study, the pair budgets are 50, 100, 200, and 400 per
configuration.  Every nonempty transition stratum receives at least
$\min(4,N_c)$ pairs.  The historical variances are shrunk toward their pooled
value with strength four.  Guarded intervals use the variance floor and the
multiplier of 1.21 described in Appendix~\ref{sec:robustness-detail},
together with finite-population corrections.
Appendix~\ref{sec:risk-proof} gives the grid of mixing weights and the
results for each value.  The judge is
\texttt{mlx-community/Qwen2.5-7B-Instruct-4bit} (revision
\texttt{c26a38f6a37d}).  Its four probabilities for a pair are obtained by a
softmax over the logits of the four verdict tokens.

\paragraph{Code and experiment configuration.}
The original mathematics, estimator, prompt-cluster, and SummEval comparisons use
1,000 replays per configuration, and the original sensitivity analysis uses 500.  The
experiment configurations record the random seeds, the data
splits, and the versions of the scorers.  The code for sampling, analysis, and figure generation will be released publicly soon.

\end{document}

%% file: generated/paper_macros.tex
\newcommand{\PtwoClusterPairing}{66.4\%}
\newcommand{\PtwoClusterStratification}{9.5\%}
\newcommand{\PtwoCritJudgeMath}{72\%}
\newcommand{\PtwoCritRlvrConfigs}{six}
\newcommand{\PtwoFiniteSourceGainFifty}{31.9\%}
\newcommand{\PtwoFiniteSourceGainFourHundred}{60.8\%}
\newcommand{\PtwoFiniteSourceGainOneHundred}{35.4\%}
\newcommand{\PtwoFiniteSourceGainTwoHundred}{41.1\%}
\newcommand{\PtwoHbTwoHundredConfEst}{+1.50}
\newcommand{\PtwoHbTwoHundredConfLower}{+0.79}
\newcommand{\PtwoHbTwoHundredConfUpper}{+2.20}
\newcommand{\PtwoHbTwoHundredMixEst}{+1.61}
\newcommand{\PtwoHbTwoHundredMixLower}{+1.00}
\newcommand{\PtwoHbTwoHundredMixUpper}{+2.22}
\newcommand{\PtwoHoConf}{22.1\%}
\newcommand{\PtwoHoConfEst}{+1.88}
\newcommand{\PtwoHoConfLower}{+0.49}
\newcommand{\PtwoHoConfUpper}{+3.27}
\newcommand{\PtwoHoMix}{25.9\%}
\newcommand{\PtwoHoMixEst}{+1.79}
\newcommand{\PtwoHoMixLower}{+0.50}
\newcommand{\PtwoHoMixUpper}{+3.09}
\newcommand{\PtwoHumanPairing}{23.3\%}
\newcommand{\PtwoHumanStratification}{-1.5\%}
\newcommand{\PtwoJudgeAccMath}{81--82\%}
\newcommand{\PtwoJudgeAccQa}{66--78\%}
\newcommand{\PtwoJudgeCells}{48}
\newcommand{\PtwoJudgeProxyRatio}{1.70$\times$}
\newcommand{\PtwoLadderConfImproved}{23}
\newcommand{\PtwoLadderConfReduction}{18.9\%}
\newcommand{\PtwoLadderMixOverConf}{5.5\%}
\newcommand{\PtwoLadderMixReduction}{23.1\%}
\newcommand{\PtwoLadderOracleReduction}{36.0\%}
\newcommand{\PtwoLadderSourceReduction}{33.7\%}
\newcommand{\PtwoMeanCoverage}{99.2\%}
\newcommand{\PtwoMinCoverage}{97.1\%}
\newcommand{\PtwoPairingReduction}{43.8\%}
\newcommand{\PtwoProsEstimate}{+1.67}
\newcommand{\PtwoProsHoldoutReduction}{35.2\%}
\newcommand{\PtwoProsLabelReduction}{77.5\%}
\newcommand{\PtwoProsLower}{+0.59}
\newcommand{\PtwoProsTruth}{+1.58}
\newcommand{\PtwoProsUpper}{+2.74}
\newcommand{\PtwoProxyAccMath}{90--99\%}
\newcommand{\PtwoProxyAccQa}{82--92\%}
\newcommand{\PtwoPxAccNq}{82.5--83.6\%}
\newcommand{\PtwoPxAccQwen}{97.3--98.7\%}
\newcommand{\PtwoPxAccStrict}{90.3--91.6\%}
\newcommand{\PtwoPxAccTq}{91.0--92.2\%}
\newcommand{\PtwoPxCorr}{0.96}
\newcommand{\PtwoPxGainNq}{21.2--28.1\%}
\newcommand{\PtwoPxGainQwen}{53.7--62.3\%}
\newcommand{\PtwoPxGainStrict}{37.3--42.1\%}
\newcommand{\PtwoPxGainTq}{43.5--51.7\%}
\newcommand{\PtwoPxJudgeAcc}{66--82\%}
\newcommand{\PtwoPxJudgeMathGain}{0.2--1.3\%}
\newcommand{\PtwoPxJudgeMax}{13.3\%}
\newcommand{\PtwoPxJudgeMedian}{1.1\%}
\newcommand{\PtwoPxJudgeWorse}{5}
\newcommand{\PtwoQaAllPairsCells}{80}
\newcommand{\PtwoQaAllPairsSourceWorse}{10}
\newcommand{\PtwoQaCells}{24}
\newcommand{\PtwoQaConfReduction}{4.4\%}
\newcommand{\PtwoQaCoverageMean}{98.6\%}
\newcommand{\PtwoQaCoverageMin}{96.2\%}
\newcommand{\PtwoQaJudgeMax}{63.1\%}
\newcommand{\PtwoQaJudgeMin}{40.2\%}
\newcommand{\PtwoQaMixReduction}{7.4\%}
\newcommand{\PtwoQaOracleReduction}{17.1\%}
\newcommand{\PtwoQaPairing}{19.3\%}
\newcommand{\PtwoQaSourceReduction}{16.6\%}
\newcommand{\PtwoQaStrata}{10.1\%}
\newcommand{\PtwoQaTruthMax}{14.5}
\newcommand{\PtwoQaTruthMin}{6.0}
\newcommand{\PtwoResidualCorrMax}{0.84}
\newcommand{\PtwoResidualCorrMin}{0.59}
\newcommand{\PtwoRiskAlpha}{0.2}
\newcommand{\PtwoRiskContinuousBound}{25\%}
\newcommand{\PtwoRiskNaturalImproved}{24/24}
\newcommand{\PtwoRiskNaturalReduction}{11.5\%}
\newcommand{\PtwoRiskPureStressWorst}{1.19$\times$}
\newcommand{\PtwoRiskStressWorst}{1.03$\times$}
\newcommand{\PtwoSensitivityAllMinCoverage}{94.4\%}
\newcommand{\PtwoSensitivityMinCoverage}{97.0\%}
\newcommand{\PtwoStrataConfMath}{28.2\%}
\newcommand{\PtwoStrataConfQa}{12.3\%}
\newcommand{\PtwoStrataMixMath}{32.0\%}
\newcommand{\PtwoStrataMixQa}{15.9\%}
\newcommand{\PtwoTransitionReduction}{12.7\%}

%% file: generated/table_rmse_steps.tex
\begin{tabular}{lrrrrrrr}
\toprule
Family & Unpaired & \shortstack{Paired\\SRS} & \shortstack{+\\Strata} & \shortstack{+\\Conf.} & \shortstack{+\\Hist.} & \shortstack{Source-\\Neyman} & Oracle \\
\midrule
Math / strict & 3.26 & 1.59 & 1.39 & 1.10 & 1.01 & 0.81 & 0.77 \\
Math / Qwen & 1.62 & 1.04 & 0.90 & 0.81 & 0.80 & 0.83 & 0.79 \\
QA / NQ & 4.73 & 3.79 & 3.48 & 3.37 & 3.30 & 3.38 & 3.25 \\
QA / TriviaQA & 3.10 & 2.07 & 1.82 & 1.65 & 1.59 & 1.44 & 1.35 \\
\bottomrule
\end{tabular}

%% file: generated/table_icml_baselines_ladder.tex
\begin{tabular}{lrrrr}
\toprule
 & \multicolumn{4}{c}{Pairs per seed $B$} \\
\cmidrule(lr){2-5}
Method & 50 & 100 & 200 & 400 \\
\midrule
\multicolumn{5}{l}{\emph{Estimators on a shared paired SRS sample}} \\
Classical & 2.02 & 1.31 & 0.89 & 0.55 \\
CVE / PPI++ & 1.11 & 0.77 & 0.50 & 0.31 \\
\midrule
\multicolumn{5}{l}{\emph{Sampling designs with transition strata}} \\
Proportional allocation & 0.99 & 0.69 & 0.48 & 0.29 \\
Confidence allocation & 0.84 & 0.58 & 0.39 & 0.21 \\
Source-Neyman allocation & 0.75 & 0.50 & 0.29 & 0.12 \\
\bottomrule
\end{tabular}

%% file: generated/table_risk_capped_ladder.tex
\begin{tabular}{lrrr}
\toprule
 & \multicolumn{2}{c}{Median ratio} & Stress \\
\cmidrule(lr){2-3}\cmidrule(lr){4-4}
$\alpha$ & Prop.\ base & Conf.\ base & Largest ratio \\
\midrule
0.1 & 0.94 & 0.97 & 1.03 \\
0.2 & 0.89 & 0.95 & 1.03 \\
1/3 & 0.82 & 0.92 & 1.07 \\
0.5 & 0.77 & 0.90 & 1.09 \\
0.75 & 0.71 & 0.85 & 1.13 \\
1.0 & 0.66 & 0.82 & 1.19 \\
\bottomrule
\end{tabular}

%% file: generated/table_holdout_budgets.tex
\begin{tabular}{rlll}
\toprule
Pairs & Source-Neyman & Confidence & Conf.+Hist. \\
\midrule
50 & $+1.48$ [$-0.49$, $+3.45$] & $+1.96$ [$-0.22$, $+4.15$] & $+1.91$ [$-0.15$, $+3.97$] \\
100 & $+1.67$ [$+0.59$, $+2.74$] & $+1.88$ [$+0.49$, $+3.27$] & $+1.79$ [$+0.50$, $+3.09$] \\
200 & $+1.69$ [$+1.39$, $+2.00$] & $+1.50$ [$+0.79$, $+2.20$] & $+1.61$ [$+1.00$, $+2.22$] \\
400 & $+1.58$ [$+1.56$, $+1.59$] & $+1.58$ [$+1.56$, $+1.59$] & $+1.58$ [$+1.56$, $+1.59$] \\
\bottomrule
\end{tabular}

%% file: generated/table_gains.tex
\begin{tabular}{lrrrrrr}
\toprule
 & \multicolumn{2}{c}{Design} & \multicolumn{4}{c}{Allocation} \\
\cmidrule(lr){2-3}\cmidrule(lr){4-7}
Family & Pairing & Strata & Conf. & \shortstack{Conf.+\\Hist.} & \shortstack{Source-\\Neyman} & Oracle \\
\midrule
Math / strict & 52.1\% & 12.5\% & 22.2\% & 29.1\% & 45.8\% & 49.7\% \\
Math / Qwen & 33.8\% & 13.8\% & 10.7\% & 12.4\% & 11.5\% & 14.4\% \\
QA / NQ & 18.0\% & 8.7\% & 3.3\% & 5.8\% & 6.5\% & 8.8\% \\
QA / TriviaQA & 34.1\% & 12.1\% & 7.1\% & 10.5\% & 20.9\% & 25.5\% \\
\bottomrule
\end{tabular}

%% file: generated/table_design.tex
\begin{tabular}{lllrr}
\toprule
Family & Reference & Proxy & Questions & Proxy acc. \\
\midrule
Math / strict & Math-Verify & Strict scorer & 250 & 90.3--91.6\% \\
Math / Qwen & Math-Verify & Qwen scorer & 250 & 97.3--98.7\% \\
QA / NQ & Human & Lexical match & 3{,}020 & 82.5--83.6\% \\
QA / TriviaQA & Human & Lexical match & 1{,}938 & 91.0--92.2\% \\
\bottomrule
\end{tabular}

%% file: main.bbl
\begin{thebibliography}{50}
\providecommand{\natexlab}[1]{#1}

\bibitem[{Angelopoulos et~al.(2023)Angelopoulos, Bates, Fannjiang, Jordan, and Zrnic}]{angelopoulos2023ppi}
Anastasios~N. Angelopoulos, Stephen Bates, Clara Fannjiang, Michael~I. Jordan, and Tijana Zrnic. 2023.
\newblock \href {https://doi.org/10.1126/science.adi6000} {Prediction-powered inference}.
\newblock \emph{Science}, 382(6671):669--674.

\bibitem[{Angelopoulos et~al.(2026)Angelopoulos, Duchi, and Zrnic}]{angelopoulos2024ppiplus}
Anastasios~N. Angelopoulos, John~C. Duchi, and Tijana Zrnic. 2026.
\newblock \href {https://doi.org/10.1214/26-aoas2215} {{PPI++}: Efficient prediction-powered inference}.
\newblock \emph{The Annals of Applied Statistics}, 20(3):2235\textendash{}2252.

\bibitem[{Ashouritaklimi et~al.(2026)Ashouritaklimi, Kilian, Huang, Rainforth, and Caron}]{ashouritaklimi2026ppat}
Kianoosh Ashouritaklimi, Valentin Kilian, Daolang Huang, Tom Rainforth, and Fran{\c{c}}ois Caron. 2026.
\newblock \href {https://doi.org/10.48550/arXiv.2607.08347} {Prediction-powered active testing}.
\newblock \emph{arXiv preprint arXiv:2607.08347}.

\bibitem[{Baik et~al.(2023)Baik, Byon, and Ko}]{baik2023robust}
Seung~Min Baik, Eunshin Byon, and Young~Myoung Ko. 2023.
\newblock \href {https://arxiv.org/abs/2306.09020} {Distributionally robust stratified sampling for stochastic simulations with multiple uncertain input models}.
\newblock \emph{arXiv preprint arXiv:2306.09020}.

\bibitem[{Boyeau et~al.(2025)Boyeau, Angelopoulos, Li, Yosef, Malik, and Jordan}]{boyeau2025autoeval}
Pierre Boyeau, Anastasios~Nikolas Angelopoulos, Tianle Li, Nir Yosef, Jitendra Malik, and Michael~I. Jordan. 2025.
\newblock \href {https://proceedings.mlr.press/v267/boyeau25a.html} {{AutoEval} done right: Using synthetic data for model evaluation}.
\newblock In \emph{Proceedings of the 42nd International Conference on Machine Learning}, volume 267 of \emph{Proceedings of Machine Learning Research}, pages 5276--5290. PMLR.

\bibitem[{Chaganty et~al.(2018)Chaganty, Mussmann, and Liang}]{chaganty2018price}
Arun Chaganty, Stephen Mussmann, and Percy Liang. 2018.
\newblock \href {https://doi.org/10.18653/v1/P18-1060} {The price of debiasing automatic metrics in natural language evaluation}.
\newblock In \emph{Proceedings of the 56th Annual Meeting of the Association for Computational Linguistics (Volume 1: Long Papers)}, pages 643--653. Association for Computational Linguistics.

\bibitem[{Chatzi et~al.(2024)Chatzi, Straitouri, Thejaswi, and Gomez~Rodriguez}]{chatzi2024ranking}
Ivi Chatzi, Eleni Straitouri, Suhas Thejaswi, and Manuel Gomez~Rodriguez. 2024.
\newblock \href {https://doi.org/10.52202/079017-3594} {Prediction-powered ranking of large language models}.
\newblock In \emph{Advances in Neural Information Processing Systems}, volume~37.

\bibitem[{Cochran(1977)}]{cochran1977sampling}
William~G. Cochran. 1977.
\newblock \href {https://www.wiley.com/en-us/shop/general-introductory-statistics/sampling-techniques-3rd-edition-p-9780471162407} {\emph{Sampling Techniques}}, 3 edition.
\newblock John Wiley \& Sons.

\bibitem[{Dong et~al.(2026)Dong, Zhang, Zhou, Jin, Wu, and Zhang}]{dong2026comparative}
Zihan Dong, Zhixian Zhang, Yang Zhou, Can Jin, Ruijia Wu, and Linjun Zhang. 2026.
\newblock \href {https://proceedings.mlr.press/v306/dong26o.html} {Evaluating {LLMs} when they do not know the answer: Statistical evaluation of mathematical reasoning via comparative signals}.
\newblock In \emph{Proceedings of the 43rd International Conference on Machine Learning}, volume 306 of \emph{Proceedings of Machine Learning Research}, pages 26099--26126. PMLR.

\bibitem[{Dorner et~al.(2025)Dorner, Nastl, and Hardt}]{dorner2025limits}
Florian~E. Dorner, Vivian~Y. Nastl, and Moritz Hardt. 2025.
\newblock \href {https://arxiv.org/abs/2410.13341} {Limits to scalable evaluation at the frontier: {LLM} as judge won't beat twice the data}.
\newblock In \emph{International Conference on Learning Representations}.

\bibitem[{Eyre and Madras(2025)}]{eyre2025regression}
Benjamin Eyre and David Madras. 2025.
\newblock \href {https://proceedings.mlr.press/v267/eyre25a.html} {Regression for the mean: Auto-evaluation and inference with few labels through post-hoc regression}.
\newblock In \emph{Proceedings of the 42nd International Conference on Machine Learning}, volume 267 of \emph{Proceedings of Machine Learning Research}, pages 15596--15612. PMLR.

\bibitem[{Fabbri et~al.(2021)Fabbri, Kry{\'s}ci{\'n}ski, McCann, Xiong, Socher, and Radev}]{fabbri2021summeval}
Alexander~R. Fabbri, Wojciech Kry{\'s}ci{\'n}ski, Bryan McCann, Caiming Xiong, Richard Socher, and Dragomir Radev. 2021.
\newblock \href {https://doi.org/10.1162/tacl_a_00373} {{SummEval}: Re-evaluating summarization evaluation}.
\newblock \emph{Transactions of the Association for Computational Linguistics}, 9:391--409.

\bibitem[{Feng and Shi(2026)}]{feng2026base}
Ji~Feng and Zhouxing Shi. 2026.
\newblock \href {https://arxiv.org/abs/2606.15972} {Formalize once, edit the rest: Efficient {Lean}-based answer selection for math reasoning}.
\newblock \emph{arXiv preprint arXiv:2606.15972}.

\bibitem[{Fisch et~al.(2024)Fisch, Maynez, Hofer, Dhingra, Globerson, and Cohen}]{fisch2024stratppi}
Adam Fisch, Joshua Maynez, R.~Alex Hofer, Bhuwan Dhingra, Amir Globerson, and William~W. Cohen. 2024.
\newblock \href {https://doi.org/10.52202/079017-3541} {Stratified prediction-powered inference for effective hybrid evaluation of language models}.
\newblock In \emph{Advances in Neural Information Processing Systems}, volume~37, pages 111489--111514.

\bibitem[{Fujinuma(2026)}]{fujinuma2026contrastive}
Yoshinari Fujinuma. 2026.
\newblock \href {https://doi.org/10.18653/v1/2026.findings-acl.657} {Contrastive decoding mitigates score range bias in {LLM}-as-a-judge}.
\newblock In \emph{Findings of the Association for Computational Linguistics: ACL 2026}, pages 13404--13418. Association for Computational Linguistics.

\bibitem[{Gao et~al.(2026)Gao, Sicilia, and Shi}]{gao2026ppe}
Mingqi Gao, Anthony Sicilia, and Weiyan Shi. 2026.
\newblock \href {https://doi.org/10.48550/arXiv.2608.26638} {Which metrics save the most human annotation? {P}rediction-powered evaluation and meta-evaluation}.
\newblock \emph{arXiv preprint arXiv:2608.26638}.

\bibitem[{Gligori{\'c} et~al.(2025)Gligori{\'c}, Zrnic, Lee, Cand{\`e}s, and Jurafsky}]{gligoric2025unconfident}
Kristina Gligori{\'c}, Tijana Zrnic, Cinoo Lee, Emmanuel Cand{\`e}s, and Dan Jurafsky. 2025.
\newblock \href {https://doi.org/10.18653/v1/2025.naacl-long.179} {Can unconfident {LLM} annotations be used for confident conclusions?}
\newblock In \emph{Proceedings of the 2025 Conference of the Nations of the Americas Chapter of the Association for Computational Linguistics: Human Language Technologies (Volume 1: Long Papers)}, pages 3514--3533. Association for Computational Linguistics.

\bibitem[{Gui and Shen(2026)}]{gui2026pruning}
Zhengtao Gui and Weining Shen. 2026.
\newblock \href {https://arxiv.org/abs/2610.25739} {How much does one wrong answer cost? {E}rror propagation in constraint pruning with noisy {LLM} oracles}.
\newblock \emph{arXiv preprint arXiv:2610.25739}.

\bibitem[{Gui et~al.(2026)Gui, Yang, and Shi}]{gui2026robustness}
Zhengtao Gui, Sheng Yang, and Zhouxing Shi. 2026.
\newblock \href {https://arxiv.org/abs/2606.14867} {Evaluating the robustness of proof autoformalization in {Lean} 4}.
\newblock \emph{arXiv preprint arXiv:2606.14867}.

\bibitem[{Hendrycks et~al.(2021)Hendrycks, Burns, Kadavath, Arora, Basart, Tang, Song, and Steinhardt}]{hendrycks2021math}
Dan Hendrycks, Collin Burns, Saurav Kadavath, Akul Arora, Steven Basart, Eric Tang, Dawn Song, and Jacob Steinhardt. 2021.
\newblock \href {https://datasets-benchmarks-proceedings.neurips.cc/paper_files/paper/2021/hash/be83ab3ecd0db773eb2dc1b0a17836a1-Abstract-round2.html} {Measuring mathematical problem solving with the {MATH} dataset}.
\newblock In \emph{Proceedings of the Neural Information Processing Systems Track on Datasets and Benchmarks}, volume~1.

\bibitem[{Hesterberg(1995)}]{hesterberg1995weighted}
Tim Hesterberg. 1995.
\newblock \href {https://doi.org/10.1080/00401706.1995.10484303} {Weighted average importance sampling and defensive mixture distributions}.
\newblock \emph{Technometrics}, 37(2):185--194.

\bibitem[{Huang et~al.(2024)Huang, Yang, and Fu}]{huang2024active}
Yiran Huang, Jian-Feng Yang, and Haoda Fu. 2024.
\newblock \href {https://arxiv.org/abs/2501.00277} {Efficient human-in-the-loop active learning: A novel framework for data labeling in {AI} systems}.
\newblock \emph{arXiv preprint arXiv:2501.00277}.

\bibitem[{Joshi et~al.(2017)Joshi, Choi, Weld, and Zettlemoyer}]{joshi2017triviaqa}
Mandar Joshi, Eunsol Choi, Daniel Weld, and Luke Zettlemoyer. 2017.
\newblock \href {https://aclanthology.org/P17-1147/} {{TriviaQA}: A large scale distantly supervised challenge dataset for reading comprehension}.
\newblock In \emph{Proceedings of the 55th Annual Meeting of the Association for Computational Linguistics (Volume 1: Long Papers)}, pages 1601--1611. Association for Computational Linguistics.

\bibitem[{Kossen et~al.(2021)Kossen, Farquhar, Gal, and Rainforth}]{kossen2021active}
Jannik Kossen, Sebastian Farquhar, Yarin Gal, and Tom Rainforth. 2021.
\newblock \href {https://proceedings.mlr.press/v139/kossen21a.html} {Active testing: Sample-efficient model evaluation}.
\newblock In \emph{Proceedings of the 38th International Conference on Machine Learning}, volume 139 of \emph{Proceedings of Machine Learning Research}, pages 5753--5763.

\bibitem[{Kwiatkowski et~al.(2019)Kwiatkowski, Palomaki, Redfield, Collins, Parikh, Alberti, Epstein, Polosukhin, Devlin, Lee, Toutanova, Jones, Kelcey, Chang, Dai, Uszkoreit, Le, and Petrov}]{kwiatkowski2019natural}
Tom Kwiatkowski, Jennimaria Palomaki, Olivia Redfield, Michael Collins, Ankur Parikh, Chris Alberti, Danielle Epstein, Illia Polosukhin, Jacob Devlin, Kenton Lee, Kristina Toutanova, Llion Jones, Matthew Kelcey, Ming-Wei Chang, Andrew~M. Dai, Jakob Uszkoreit, Quoc Le, and Slav Petrov. 2019.
\newblock \href {https://aclanthology.org/Q19-1026/} {Natural questions: A benchmark for question answering research}.
\newblock \emph{Transactions of the Association for Computational Linguistics}, 7:452--466.

\bibitem[{Kydl{\'i}{\v{c}}ek(2026)}]{kydlicek2026mathverify}
Hynek Kydl{\'i}{\v{c}}ek. 2026.
\newblock \href {https://github.com/huggingface/Math-Verify} {{Math-Verify}: Math verification library}.
\newblock Software, version 0.9.0.

\bibitem[{Lambert et~al.(2024)Lambert, Morrison, Pyatkin, Huang, Ivison, Brahman, Miranda, Liu, Dziri, Lyu, Gu, Malik, Graf, Hwang, Yang, Le~Bras, Tafjord, Wilhelm, Soldaini, Smith, Wang, Dasigi, and Hajishirzi}]{lambert2024tulu3}
Nathan Lambert, Jacob Morrison, Valentina Pyatkin, Shengyi Huang, Hamish Ivison, Faeze Brahman, Lester James~V. Miranda, Alisa Liu, Nouha Dziri, Shane Lyu, Yuling Gu, Saumya Malik, Victoria Graf, Jena~D. Hwang, Jiangjiang Yang, Ronan Le~Bras, Oyvind Tafjord, Chris Wilhelm, Luca Soldaini, and 4 others. 2024.
\newblock \href {https://arxiv.org/abs/2411.15124} {{T{\"u}lu} 3: Pushing frontiers in open language model post-training}.
\newblock \emph{arXiv preprint arXiv:2411.15124}.

\bibitem[{Lee et~al.(2026)Lee, Zeng, Jeong, Sohn, and Lee}]{lee2025report}
Chungpa Lee, Thomas Zeng, Jongwon Jeong, Jy-yong Sohn, and Kangwook Lee. 2026.
\newblock \href {https://proceedings.mlr.press/v306/lee26bl.html} {How to correctly report {LLM}-as-a-judge evaluations}.
\newblock In \emph{Proceedings of the 43rd International Conference on Machine Learning}, volume 306 of \emph{Proceedings of Machine Learning Research}, pages 65231--65252. PMLR.

\bibitem[{Li et~al.(2025)Li, Zrnic, and Cand{\`e}s}]{li2025robust}
Puheng Li, Tijana Zrnic, and Emmanuel Cand{\`e}s. 2025.
\newblock \href {https://doi.org/10.52202/085713-2312} {Robust sampling for active statistical inference}.
\newblock In \emph{Advances in Neural Information Processing Systems}, volume~38, pages 76645--76674.

\bibitem[{Liu et~al.(2026{\natexlab{a}})Liu, Zou, Gui, and Xue}]{liu2026separating}
Yang Liu, Ran Zou, Zhengtao Gui, and Chao Xue. 2026{\natexlab{a}}.
\newblock \href {https://arxiv.org/abs/2610.38282} {Human evaluation with automatic scores: Separating sampling and estimation gains}.
\newblock \emph{arXiv preprint arXiv:2610.38282}.

\bibitem[{Liu et~al.(2026{\natexlab{b}})Liu, Zhang, Liu, and Zhu}]{liu2026active}
Zeli Liu, Jiancheng Zhang, Cong Liu, and Yinglun Zhu. 2026{\natexlab{b}}.
\newblock \href {https://doi.org/10.48550/arXiv.2605.10075} {Active testing of large language models via approximate {N}eyman allocation}.
\newblock \emph{arXiv preprint arXiv:2605.10075}.

\bibitem[{Ma and Cand{\`e}s(2026)}]{ma2026opal}
Virginia~L. Ma and Emmanuel~J. Cand{\`e}s. 2026.
\newblock \href {https://doi.org/10.48550/arXiv.2606.03211} {Optimized labeling resource allocation for prediction-assisted inference via {OPAL}}.
\newblock \emph{arXiv preprint arXiv:2606.03211}.

\bibitem[{McNemar(1947)}]{mcnemar1947note}
Quinn McNemar. 1947.
\newblock \href {https://doi.org/10.1007/BF02295996} {Note on the sampling error of the difference between correlated proportions or percentages}.
\newblock \emph{Psychometrika}, 12(2):153--157.

\bibitem[{Miller(2024)}]{miller2024error}
Evan Miller. 2024.
\newblock \href {https://arxiv.org/abs/2411.00640} {Adding error bars to evals: A statistical approach to language model evaluations}.
\newblock \emph{arXiv preprint arXiv:2411.00640}.

\bibitem[{Mizrahi et~al.(2024)Mizrahi, Kaplan, Malkin, Dror, Shahaf, and Stanovsky}]{mizrahi2024state}
Moran Mizrahi, Guy Kaplan, Dan Malkin, Rotem Dror, Dafna Shahaf, and Gabriel Stanovsky. 2024.
\newblock \href {https://doi.org/10.1162/tacl_a_00681} {State of what art? {A} call for multi-prompt {LLM} evaluation}.
\newblock \emph{Transactions of the Association for Computational Linguistics}, 12:933--949.

\bibitem[{Owen and Zhou(2000)}]{owen2000safe}
Art Owen and Yi~Zhou. 2000.
\newblock \href {https://doi.org/10.1080/01621459.2000.10473909} {Safe and effective importance sampling}.
\newblock \emph{Journal of the American Statistical Association}, 95(449):135--143.

\bibitem[{Satterthwaite(1946)}]{satterthwaite1946approximate}
Franklin~E. Satterthwaite. 1946.
\newblock \href {https://doi.org/10.2307/3002019} {An approximate distribution of estimates of variance components}.
\newblock \emph{Biometrics Bulletin}, 2(6):110--114.

\bibitem[{Sawade et~al.(2012)Sawade, Landwehr, and Scheffer}]{sawade2012active}
Christoph Sawade, Niels Landwehr, and Tobias Scheffer. 2012.
\newblock \href {https://papers.nips.cc/paper/4495-active-comparison-of-prediction-models} {Active comparison of prediction models}.
\newblock In \emph{Advances in Neural Information Processing Systems}, volume~25.

\bibitem[{Sclar et~al.(2024)Sclar, Choi, Tsvetkov, and Suhr}]{sclar2024quantifying}
Melanie Sclar, Yejin Choi, Yulia Tsvetkov, and Alane Suhr. 2024.
\newblock \href {https://arxiv.org/abs/2310.11324} {Quantifying language models' sensitivity to spurious features in prompt design or: How {I} learned to start worrying about prompt formatting}.
\newblock In \emph{International Conference on Learning Representations}.

\bibitem[{Truong et~al.(2025)Truong, Tu, Liang, Li, and Koyejo}]{truong2025reliable}
Sang~T. Truong, Yuheng Tu, Percy Liang, Bo~Li, and Sanmi Koyejo. 2025.
\newblock \href {https://proceedings.mlr.press/v267/truong25c.html} {Reliable and efficient amortized model-based evaluation}.
\newblock In \emph{Proceedings of the 42nd International Conference on Machine Learning}, volume 267 of \emph{Proceedings of Machine Learning Research}, pages 60238--60265. PMLR.

\bibitem[{Tu et~al.(2026)Tu, Ni, and Bi}]{tu2026reasoning}
Minzhu Tu, Shiyu Ni, and Keping Bi. 2026.
\newblock \href {https://doi.org/10.18653/v1/2026.acl-long.2082} {How long reasoning chains influence {LLM}s' judgment of answer factuality}.
\newblock In \emph{Proceedings of the 64th Annual Meeting of the Association for Computational Linguistics (Volume 1: Long Papers)}, pages 44957--44972. Association for Computational Linguistics.

\bibitem[{Wang et~al.(2023)Wang, Cheng, Guo, Yue, Ding, Xu, Wang, Hu, Zhang, and Zhang}]{wang2023evouna}
Cunxiang Wang, Sirui Cheng, Qipeng Guo, Yuanhao Yue, Bowen Ding, Zhikun Xu, Yidong Wang, Xiangkun Hu, Zheng Zhang, and Yue Zhang. 2023.
\newblock \href {https://proceedings.neurips.cc/paper_files/paper/2023/hash/f323d594aa5d2c68154433a131c07959-Abstract-Datasets_and_Benchmarks.html} {Evaluating open-{QA} evaluation}.
\newblock In \emph{Advances in Neural Information Processing Systems}, volume~36.

\bibitem[{Wright(2016)}]{wright2016allocation}
Tommy Wright. 2016.
\newblock \href {https://www.census.gov/library/working-papers/2016/adrm/rrs2016-03.html} {Two optimal exact sample allocation algorithms: Sampling variance decomposition is key}.
\newblock Technical Report RRS2016-03, U.S. Census Bureau.

\bibitem[{Xie et~al.(2021)Xie, Lai, Xiong, Zhang, and Soatto}]{xie2021regression}
Yuqing Xie, Yi-An Lai, Yuanjun Xiong, Yi~Zhang, and Stefano Soatto. 2021.
\newblock \href {https://doi.org/10.18653/v1/2021.acl-long.515} {Regression bugs are in your model! {M}easuring, reducing and analyzing regressions in {NLP} model updates}.
\newblock In \emph{Proceedings of the 59th Annual Meeting of the Association for Computational Linguistics and the 11th International Joint Conference on Natural Language Processing (Volume 1: Long Papers)}, pages 6589--6602. Association for Computational Linguistics.

\bibitem[{Xu et~al.(2026)Xu, Zhou, Nguyen, Xiong, and Joty}]{xu2026j4r}
Austin Xu, Yilun Zhou, Xuan-Phi Nguyen, Caiming Xiong, and Shafiq Joty. 2026.
\newblock \href {https://doi.org/10.18653/v1/2026.acl-long.67} {{J4R}: Learning to judge with equivalent initial state group relative policy optimization}.
\newblock In \emph{Proceedings of the 64th Annual Meeting of the Association for Computational Linguistics (Volume 1: Long Papers)}, pages 1492--1511. Association for Computational Linguistics.

\bibitem[{Yang et~al.(2024{\natexlab{a}})Yang, Yang, Zhang, Hui, Zheng, Yu, Li, Liu, Huang, Wei et~al.}]{yang2024qwen25}
An~Yang, Baosong Yang, Beichen Zhang, Binyuan Hui, Bo~Zheng, Bowen Yu, Chengyuan Li, Dayiheng Liu, Fei Huang, Haoran Wei, et~al. 2024{\natexlab{a}}.
\newblock \href {https://arxiv.org/abs/2412.15115} {{Qwen2.5} technical report}.
\newblock \emph{arXiv preprint arXiv:2412.15115}.

\bibitem[{Yang et~al.(2024{\natexlab{b}})Yang, Zhang, Hui, Gao, Yu, Li, Liu, Tu, Zhou, Lin, Lu, Xue, Lin, Liu, Ren, and Zhang}]{yang2024qwen25math}
An~Yang, Beichen Zhang, Binyuan Hui, Bofei Gao, Bowen Yu, Chengpeng Li, Dayiheng Liu, Jianhong Tu, Jingren Zhou, Junyang Lin, Keming Lu, Mingfeng Xue, Runji Lin, Tianyu Liu, Xingzhang Ren, and Zhenru Zhang. 2024{\natexlab{b}}.
\newblock \href {https://arxiv.org/abs/2409.12122} {{Qwen2.5-Math} technical report: Toward mathematical expert model via self-improvement}.
\newblock \emph{arXiv preprint arXiv:2409.12122}.

\bibitem[{Yin et~al.(2026)Yin, Zhou, Wang, Zhang, Shao, Hao, Gu, Liu, Singla, Liu, Xing, Liu, Jin, and Hu}]{yin2026decentralized}
Yanbin Yin, Kun Zhou, Zhen Wang, Xiangdong Zhang, Yifei Shao, Shibo Hao, Yi~Gu, Jieyuan Liu, Somanshu Singla, Tianyang Liu, Eric~P. Xing, Zhengzhong Liu, Haojian Jin, and Zhiting Hu. 2026.
\newblock \href {https://doi.org/10.18653/v1/2026.acl-long.1639} {Decentralized arena: Towards democratic and scalable automatic evaluation of language models}.
\newblock In \emph{Proceedings of the 64th Annual Meeting of the Association for Computational Linguistics (Volume 1: Long Papers)}, pages 35453--35469. Association for Computational Linguistics.

\bibitem[{Zhou et~al.(2025)Zhou, Song, and Zanette}]{zhou2025cve}
Zhaoyi Zhou, Yuda Song, and Andrea Zanette. 2025.
\newblock \href {https://proceedings.mlr.press/v267/zhou25v.html} {Accelerating unbiased {LLM} evaluation via synthetic feedback}.
\newblock In \emph{Proceedings of the 42nd International Conference on Machine Learning}, volume 267 of \emph{Proceedings of Machine Learning Research}, pages 79150--79167. PMLR.

\bibitem[{Zrnic and Cand{\`e}s(2024)}]{zrnic2024active}
Tijana Zrnic and Emmanuel Cand{\`e}s. 2024.
\newblock \href {https://proceedings.mlr.press/v235/zrnic24a.html} {Active statistical inference}.
\newblock In \emph{Proceedings of the 41st International Conference on Machine Learning}, volume 235 of \emph{Proceedings of Machine Learning Research}, pages 62993--63010.

\end{thebibliography}
